\PassOptionsToPackage{table}{xcolor}
\documentclass[pmlr]{jmlr}
\usepackage{booktabs}
\usepackage{placeins}
\usepackage[T1]{fontenc}

\makeatletter
\let\ps@jmlrtps\ps@empty
\renewcommand*{\@titlefoot}{}
\makeatother

\defcitealias{gdpr2016}{Regulation (EU) 2016/679}
\newcommand{\methodname}{LesionLink}

\title[Finding the Lesion They Are Told To]{Do Text-Promptable Models Find\\the Lesion They Are Told To?\\
Towards Segmenting the Lesion a Radiologist Names}

\author{\Name{Benjamin Hamm\nametag{$^{1,2}$}} \Email{benjamin.hamm@dkfz-heidelberg.de}\\
\Name{Maximilian Rouven Rokuss\nametag{$^{1,3}$}} \Email{maximilian.rokuss@dkfz-heidelberg.de}\\
\Name{Yannick Kirchhoff\nametag{$^{1,3,4}$}} \Email{yannick.kirchhoff@dkfz-heidelberg.de}\\
\Name{Peter Maximilian Full\nametag{$^{1,5}$}} \Email{p.full@dkfz-heidelberg.de}\\
\Name{Constantin Ulrich\nametag{$^{1,6}$}} \Email{constantin.ulrich@dkfz-heidelberg.de}\\
\Name{Moritz Langenberg\nametag{$^{1,3}$}} \Email{moritz.langenberg@dkfz-heidelberg.de}\\
\Name{Rami A. {El Shafie}\nametag{$^{7,8}$}} \Email{rami.elshafie@med.uni-goettingen.de}\\
\Name{Thomas Welzel\nametag{$^{7}$}} \Email{thomas.welzel@med.uni-heidelberg.de}\\
\Name{Klaus Maier-Hein\nametag{$^{1,2,3,4,6,9,10}$}} \Email{k.maier-hein@dkfz-heidelberg.de}\\
\addr $^{1}$ Division of Medical Image Computing, German Cancer Research Center (DKFZ), Heidelberg, Germany\\
\addr $^{2}$ Medical Faculty Heidelberg, Heidelberg University, Heidelberg, Germany\\
\addr $^{3}$ Faculty of Mathematics and Computer Science, Heidelberg University, Heidelberg, Germany\\
\addr $^{4}$ HIDSS4Health -- Helmholtz Information and Data Science School for Health, Karlsruhe/Heidelberg, Germany\\
\addr $^{5}$ Heidelberg University Hospital, Heidelberg, Germany\\
\addr $^{6}$ Helmholtz Imaging, German Cancer Research Center (DKFZ), Heidelberg, Germany\\
\addr $^{7}$ Department of Radiation Oncology, Heidelberg University Hospital, Heidelberg, Germany\\
\addr $^{8}$ Department of Radiation Oncology, University Hospital G\"ottingen, G\"ottingen, Germany\\
\addr $^{9}$ National Center for Tumor Diseases (NCT) Heidelberg, a partnership between the German Cancer Research Center (DKFZ) and Heidelberg University Hospital (UKHD), Heidelberg, Germany\\
\addr $^{10}$ Pattern Analysis and Learning Group, Department of Radiation Oncology, Heidelberg University Hospital, Heidelberg, Germany}

\begin{document}

\maketitle
\makeatletter\def\@shortauthor{Hamm et al.}\makeatother

\begin{abstract}
As radiologists read a scan, they dictate their findings, such as the lesions they see.
Text-promptable segmentation models could segment and measure each lesion straight from the dictated text, but do
they reliably pick out the one lesion a finding describes?
We test this on a new benchmark of brain MRI, breast MRI and abdominal CT from 4,389 patients, in which every prompt specifies
exactly one lesion.
Each mask is scored by where it lands: on the specified lesion, the biggest, another, several or none.
The benchmark exposes a blind spot: when the specified lesion is not the patient's biggest, seven text-promptable models segment it
in at most 12\,\% of prompts.
The strongest, VoxTell, has a bias towards the biggest lesion on MRI, and global Dice hides this, because the
biggest lesion holds most of the tumor volume.
We introduce \methodname{}, a training-free agent that explicitly picks out the lesion a finding describes.
Tools find candidate lesions, and an open-weight vision--language model plans the search and judges each candidate.
Each finding is then matched to the candidate that fits it best.
When the specified lesion is not the patient's biggest, \methodname{} segments it in 57\,\% of the brain,
86\,\% of the breast and 24\,\% of the abdominal prompts, against 5, 8 and 12\,\% for VoxTell.
Its vision--language model is small enough for the hospital to host itself, so no image or report leaves it.
We will release the code, the scorer and the ODELIA and CancerVerse prompts at
\url{https://github.com/MIC-DKFZ/LesionLink}.
\end{abstract}


\section{Introduction}

Follow-up decisions often concern a single lesion among several, e.g., whether a treated metastasis grows.
Criteria such as RECIST~1.1 \citep{eisenhauer2009new} measure its diameter; its volume, however, is more
reproducible \citep{bauknecht2010intra} and shows progression earlier \citep{ocana2024volumetric}.
A volume needs a segmentation, which is slow to draw by hand, but the radiologist already describes the lesion while
dictating, for example by its size or location \citep{lee2026repcontur}.
Text-promptable segmentation models such as VoxTell \citep{rokuss2026voxtell}, SAT \citep{zhao2025large},
BiomedParse \citep{zhao2025foundation} and SegVol \citep{du2024segvol} could turn this sentence into a mask
without leaving the dictation.

This only helps if the mask aligns with the lesion specified in the sentence.
Many patients have several lesions \citep{nagai2010increases}, and which ones are measured changes the response
verdict \citep{kuhl2019validity}.
Text-promptable models, however, often segment by class: they tend to return other lesions of the specified type as well
\citep{lee2026repcontur} and hardly follow a stated size \citep{baharoon2026grounding}.
The usual scores hide whether they find the specified lesion: a mask on the biggest lesion covers most of
the tumor and keeps global Dice high.

\begin{figure}[t]
  \centering
  \includegraphics[width=\textwidth]{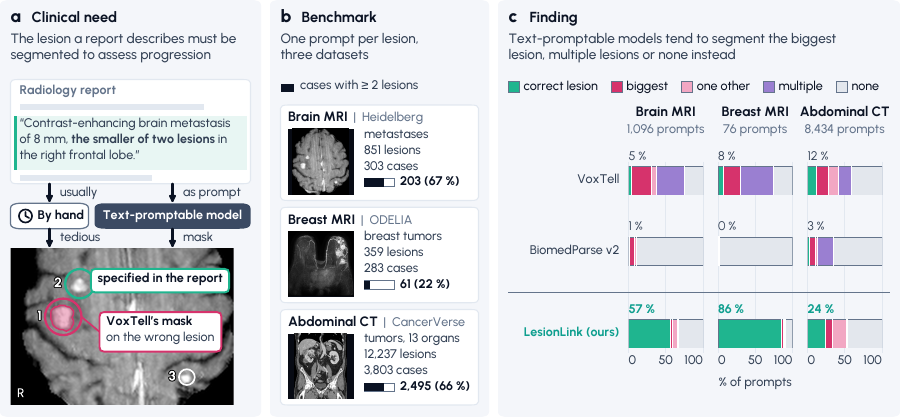}
  \caption{(a) A report sentence describes lesion~2 of three brain metastases (CE-SPACE, axial MIP; lesions numbered by
    size, 1 = biggest); VoxTell's mask (magenta) lies on lesion~1. (b) One prompt per lesion on three datasets.
    (c) Where the mask lies for prompts whose specified lesion is not the patient's biggest (\sectionref{sec:benchmark};
    none: no lesion or flood; brain: both sequences pooled). Shown are the two text-promptable models
    with the highest pooled share on the correct lesion; all methods in \tableref{tab:main}.}
  \label{fig:teaser}
\end{figure}

We therefore introduce a benchmark that scores every lesion on its own: each prompt specifies exactly one lesion, on
brain MRI, breast MRI and abdominal CT, and each mask is scored by where it lies (\figureref{fig:teaser}).
When the specified lesion is not the patient's biggest, the seven text-promptable models we test rarely segment it
alone and the strongest, VoxTell, shows a clear bias towards the biggest lesion (\sectionref{sec:results}).
Training on paired report text and masks could reduce these errors, but such data exist only for chest CT
\citep{baharoon2026ctlinktextpromptedsegmentationmodel,uhm2026decouple} and abdominal CT
\citep{lee2026repcontur,jiang2026gleve}.

Vision--language agents need no such training and can check a mask against the sentence: general-purpose agents
such as the nnInteractive Agent \citep{isensee2026nninteractive} find the lesion a request describes and segment it
with interactive tools, and other medical agents call segmentation tools as well
\citep{erdur2026agentic,li2025co,wang20263dmedagent,rokuss2026lesionagenttrainingfreeagentictumor}.
Most of them, however, send views of the patient's images to cloud models
\citep{isensee2026nninteractive,wang20263dmedagent,rokuss2026lesionagenttrainingfreeagentictumor}, for which the
GDPR \citepalias{gdpr2016} requires, e.g., pseudonymisation and a processing contract
\citep{weicken2025schwerpunkt}.

Open-weight models instead stay inside the hospital \citep{isensee2026nninteractive} but trail frontier models on medical
image benchmarks \citep{chen2024gmai,zuo2025medxpertqa} and often fail at choosing their own tool calls,
some even scoring lower with tools than without \citep{zhong2026neuroagent,gu2026ct}.
Local agents \citep{yu2025radiologist,orlando2026medscribe,zhong2026neuroagent} work around this by training for
their task \citep{gu2026ct} or following a hand-written workflow \citep{yu2025radiologist}, so
each new task needs new training data or a new workflow.

To segment the specified lesion locally, without new training data and with one workflow for all tasks, we propose
\emph{\methodname{}}, a training-free agent that, unlike a text-promptable model, makes the pick explicit.
One workflow, written once for all tasks, finds and segments candidate lesions and matches each sentence to exactly
one of them by the facts it states.
An open-weight vision--language model \citep{qwen38} fills in what differs between tasks: once per task, it plans
which tools find candidates and writes code where no tool fits, as in visual programming
\citep{gupta2023visprog,suris2023vipergpt}, and per case it reads the sentence and judges the candidates.
The model works inside a \emph{harness} whose guardrails keep each of its decisions narrow and checkable.
Our contributions are:
\begin{itemize}
  \item \textbf{A benchmark for segmenting the specified lesion:} one prompt per lesion on brain metastases from Heidelberg,
    ODELIA breast MRI \citep{muller2025european} and CancerVerse abdominal CT
    \citep{li2026cancerverse}, scoring every mask by where it lies.
  \item \textbf{Evidence of a bias towards the biggest lesion:} we show that the seven text-promptable models we
    test rarely segment a specified lesion that is not the patient's biggest, and that global Dice hides this.
  \item \textbf{\methodname{}:} an agent with a fixed harness in which the model plans only
    the parts that change between tasks; when the specified lesion is not the biggest, it segments it in 57, 86 and 24\,\% of prompts on brain MRI,
    breast MRI and abdominal CT (VoxTell: 5, 8 and 12\,\%).
\end{itemize}

\section{Methods}\label{sec:methods}

We first define the benchmark, then \methodname{}, which addresses the failure modes it reveals.

\subsection{Benchmark: segmenting the specified lesion}\label{sec:benchmark}

Given an image and one sentence of its report, a method must segment the lesion that this sentence refers to.
Existing report-grounding benchmarks cannot tell whether a method picked the right lesion: in
ReXGroundingCT \citep{baharoon2025rexgroundingct}, a finding often describes several lesions, such as nodules in one
lobe, and its mask holds all of them.
The Dice against the specified lesion cannot tell either: a low Dice shows that a method missed the lesion, but not
whether it segmented another lesion instead.
Our benchmark therefore specifies one lesion per prompt and checks which lesion each mask lies on.

\paragraph{Datasets.}
The benchmark covers three tasks.
The brain cohort has 303 patients with brain metastases from the CYBER-SPACE trial
\citep{elshafie2025cyberspace} and the SPACE-RT cohort \citep{welzel2022stereotactic}, with contrast-enhanced (CE) MPRAGE and SPACE MRI
from the same session and radiotherapy contours matched to the lesions of the report.
ODELIA \citep{muller2025european} contains 283 breast DCE-MRI exams, whose lesion masks and reports were approved by a
radiologist.
From CancerVerse \citep{li2026cancerverse} we take the 3,803 abdominal CT scans with at most ten lesions.
\appendixref{app:datasets} gives statistics and ethics approval.

\paragraph{Prompts.}
Each annotated lesion has its own prompt, a sentence that describes this lesion and no other.
We deliberately score unique sentences rather than finished reports: they mimic what a radiologist dictates while
looking at the lesion, which is the task we target.
\appendixref{app:prompts} provides more details on prompt construction.

\paragraph{Outcomes.}
For each prompt, we check which lesions of the patient the mask covers (a voxel on two overlapping lesion masks
counts for the smaller lesion).
Each mask gets the first outcome that fits: \emph{no lesion} if it is empty or touches none; \emph{flood} if under
10\,\% of its voxels lie on lesions; \emph{several lesions} if it covers at least half of two or more lesions.
Any other mask lies on the lesion holding most of its voxels: the \emph{specified lesion}, the \emph{biggest lesion}
(by volume, a benchmark construct rather than the clinical target lesion) or \emph{another lesion}
(thresholds: \appendixref{app:outcome}).
A method \emph{segments the specified lesion} when its mask gets the outcome \emph{specified lesion}.
The outcome says which lesion a mask lies on, not how well it outlines it; for that we report the lesion Dice
against the specified lesion.
We also report the global Dice of all of a patient's masks against all of its lesions, the usual class-wise score,
and Hit@0.1, an IoU with the specified lesion above 0.1.
Rank curves show how often the mask lies on the specified lesion by that lesion's size rank (by volume, 1 = biggest);
always returning the biggest lesion would score only at rank 1.
One find-all prompt per image (``Brain metastasis'', ``Malignant breast lesion'', ``Tumor'') measures how much
tumor a method finds regardless of the sentence, as the find-all Dice against the union of all lesions; \methodname{} returns every candidate its Look confirms.
To see what a model does without the sentence, we score its find-all mask as if it were the answer to every prompt
of its image.
Confidence intervals are 95\,\% percentile bootstrap intervals over patients (2,000 resamples), with a patient's
two brain sequences resampled together.
All methods receive the same sentences, each in its model's prompt template.

\paragraph{Baselines.}
We compare seven text-promptable segmentation models.
VoxTell \citep{rokuss2026voxtell}, SAT-Pro \citep{zhao2025large} and BiomedParse v2, the 3D version of BiomedParse
with a BoltzFormer decoder \citep{zhao2025foundation,zhao2025boltzmann}, segment 3D volumes and were trained on CT,
MRI and other modalities; BiomedParse \citep{zhao2025foundation} and UniBiomed \citep{wu2025unibiomed} segment 2D
slices.
SegVol \citep{du2024segvol} and M3D-LaMed \citep{bai2024m3d}, which uses SegVol as its mask decoder, were trained on
CT only, so brain and breast MRI are out of their domain.
None of the compared models was trained on ODELIA or CancerVerse.
Two lesion-grounding methods, built to segment the one lesion a sentence describes, were trained on abdominal CT with
paired report text and lesion masks, RepConTUR
\citep{lee2026repcontur} and GLeVE \citep{jiang2026gleve}.
GLeVE has public code but no trained weights, so we compare against RepConTUR, on the abdominal CT only.
We run RepConTUR in its report-grounded mode, which receives the scan's full report along with the sentence, so
that it sees the same context as \methodname{}, which matches all lesions of a report at once.
As an agent without a fixed workflow, we run the nnInteractive Agent \citep{isensee2026nninteractive} with
Qwen3.8-27B as its backbone: given the whole report, it views the image and calls nnInteractive's tools itself.

\subsection{\methodname{}}\label{sec:agent}

\begin{figure}[t]
  \centering
  \includegraphics[width=\textwidth]{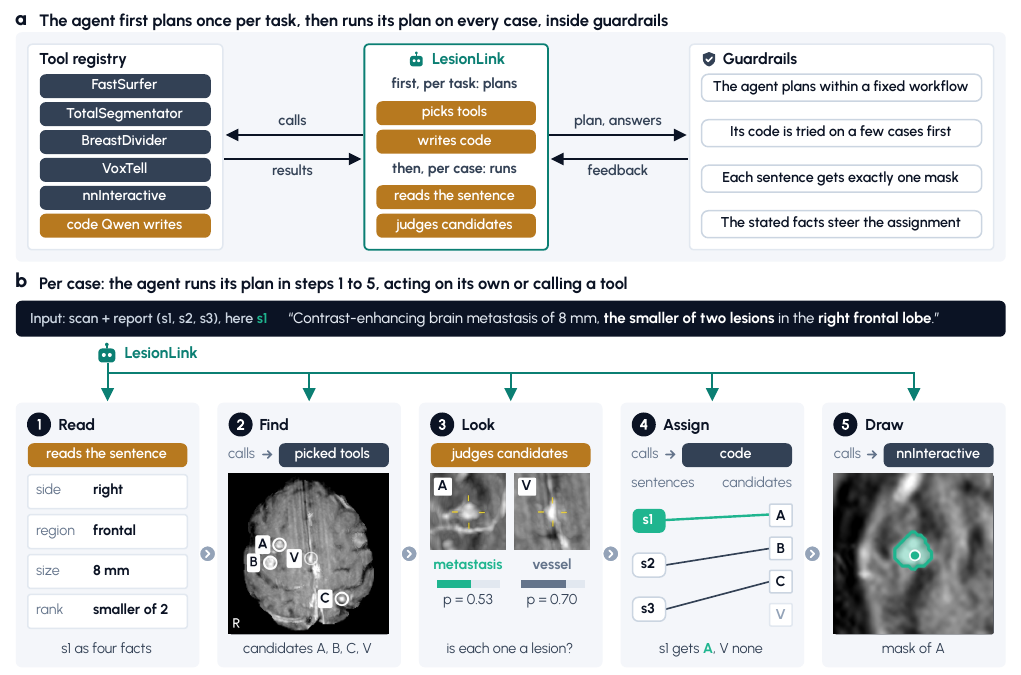}
  \caption{\methodname{}: a fixed workflow; the model plans only the parts that change between tasks.
    (a) Once per task, its model Qwen3.8-27B picks tools from the registry and writes code where none fits; per case,
    it reads the sentence and judges candidates.
    (b) Per case, the agent runs its plan in five steps, here on sentence s1 of a patient with three brain metastases
    (CE-SPACE): A, B and C are lesions 2, 1 and 3 of \figureref{fig:teaser}a, V is a vessel; p: probability of
    Qwen's answer; lines in step~4: the matching, so s1 gets A and V no sentence.}
  \label{fig:method}
\end{figure}

To segment the specified lesion, a method has to compare what the sentence states with all lesions of the patient and
pick the one that fits.
\methodname{} makes this comparison explicit (\figureref{fig:method}).
Per case, it runs five steps that are the same for every task: it reads the sentence (Read), finds candidate
lesions (Find), judges them (Look), assigns one to each sentence (Assign) and draws its mask (Draw).
Once per task, the vision--language model Qwen3.8-27B \citep{qwen38} plans the parts that differ: the tools and
code that find candidates, the view on which they are judged, and all constants; a test loop then checks this plan.
The five steps and the test loop form the \emph{harness} around the model.
Inside the harness, guardrails limit the model to narrow choices in a fixed answer format, while tools and code
find, measure, match and segment.

\paragraph{Planning once per task.}
Qwen receives a text description of the task and a registry that describes each available tool in a few lines.
The registry holds pretrained models with fixed weights (FastSurfer \citep{henschel2020fastsurfer}, TotalSegmentator
\citep{wasserthal2023totalsegmentator}, BreastDivider \citep{rokuss2025divide}, VoxTell
\citep{rokuss2026voxtell} and nnInteractive), and a menu of views for step 3.
The model answers with the plan in a fixed JSON schema: the tools of step 2, Python code for any part no tool covers,
and the view of step 3, chosen from the menu, with the structures this view must tell apart from a lesion.
Planning sees no image.
From the same registry came three different plans, each combining registry tools with code of its own: for the brain
FastSurfer and a Laplacian-of-Gaussian (LoG) blob search, for the breast BreastDivider and a candidate search, and
for the abdomen TotalSegmentator and VoxTell with a localiser.
The plan also sets all constants, e.g., LoG scales, MIP thickness and Assign weights.

\paragraph{Test loop.}
A plan written from text alone can fail, so code checks it on five random cases per task before any benchmark run.
First, the plan must run: no exception, a time limit per case and the promised output format.
Second, its candidate labels must agree with the tool outputs, e.g., side and region with the localisation tools.
Third, the view must discriminate: the model must accept a lesion in at least half of the test cases (all contain one)
but at most 95\,\% of all candidates; both bounds were fixed before any run.
Failed checks go back to the model as text (facts and tracebacks, never an image), and it corrects its
code or view until all pass.
Until the plans were frozen, nobody looked at ground truth, report--mask matches or scores; excluding these 15 cases
afterwards changes no reported result significantly.
Plan, registry, task description and view menu were then frozen; nothing was changed after the first evaluation
run.

\par\vskip 0pt plus 4\baselineskip\penalty-100\vskip 0pt plus -4\baselineskip
\paragraph{Steps per case.}
For each case, the agent runs the frozen plan in five steps.
\begin{list}{\arabic{enumi}.}{\usecounter{enumi}\setlength{\topsep}{0pt}\setlength{\partopsep}{0pt}\setlength{\itemsep}{0pt}\setlength{\parsep}{0pt}\setlength{\leftmargin}{1.2em}\setlength{\labelwidth}{1em}}
\item \emph{Read.} The model writes the facts a sentence states about its lesion into a JSON schema, e.g., its side, regions and,
where stated, rank.
\item \emph{Find.} The plan's search finds the candidate lesions, and its localisation tools give each candidate its side and region
scores.
A second search per sentence looks only where the sentence places its lesion and, if a size is given, at that size.
nnInteractive \citep{isensee2025nninteractive} then segments each candidate in 3D from a single point prompt.
The plan sets this point: on MRI the candidate's brightest voxel, where the enhancement is strongest, and on CT
the centroid of the region the search found for it.
\item \emph{Look.} The model judges each candidate on the planned view, here a slice and a thick maximum intensity projection (MIP), axial
and coronal, centred on the candidate.
For the brain, a 12\,mm MIP turns a vessel into a line, while a metastasis stays a compact spot.
The answer is lesion, a planned look-alike structure such as a vessel, or nothing.
The log-odds of lesion against the best alternative answer is its lesion evidence.
\item \emph{Assign.} For each sentence, code scores every candidate, with weights from the plan, by comparing its properties with those extracted in Read
and incorporating the evidence from Find and Look.
The Hungarian algorithm \citep{kuhn1955hungarian} then assigns one candidate to each sentence, over all sentences of
the report at once.
As each report has one sentence per annotated lesion, this joint step knows how many lesions are annotated;
\appendixref{app:single} removes this advantage by assigning each sentence alone.
\item \emph{Draw.} The output is the assigned candidate's mask from Find, reduced to the connected component at the point it was segmented from.
If this mask is empty, nnInteractive segments again from a box around the candidate.
\end{list}

\paragraph{Implementation.}
Qwen runs with vLLM \citep{kwon2023efficient} at temperature 0 with a fixed seed.
Like nnInteractive, it runs locally, so no image or report leaves the hospital.

\section{Results}\label{sec:results}

\begin{figure}[t]
  \centering
  \includegraphics[width=\textwidth]{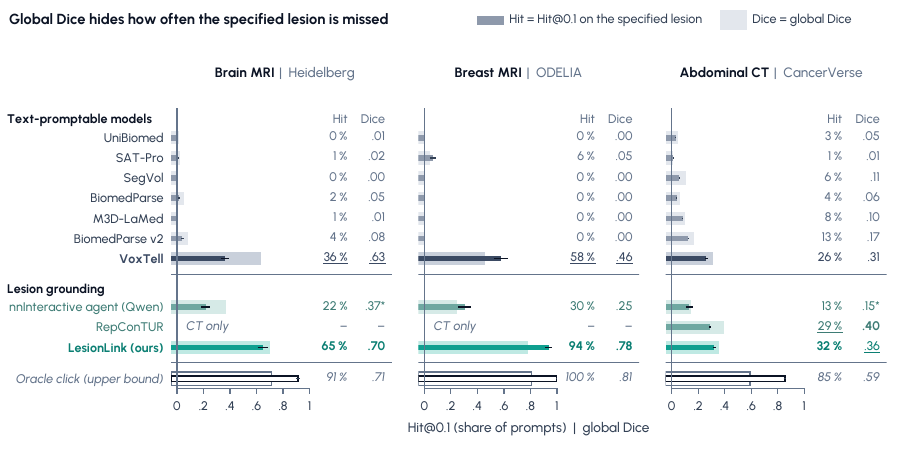}
  \caption{Main results over all prompts. Narrow bar and \emph{Hit}: Hit@0.1 (lenient), the share of prompts whose mask
    overlaps the specified lesion with IoU\,$>$\,0.1 (95\,\% bootstrap CI over patients). Wide bar and \emph{Dice}: global
    Dice. Oracle: nnInteractive clicked at the lesion centre, an upper bound. Bold: best, underlined: second best. Brain: both sequences pooled.
    nnInteractive agent (Qwen): free agent with only nnInteractive's tools; *: on a subset
    (\appendixref{app:cv-subset}). RepConTUR: given the full report. Lesion Dice and all CIs: \tableref{tab:main}.}
  \label{fig:main}
\end{figure}

\begin{figure}[t]
  \centering
  \includegraphics[width=\textwidth]{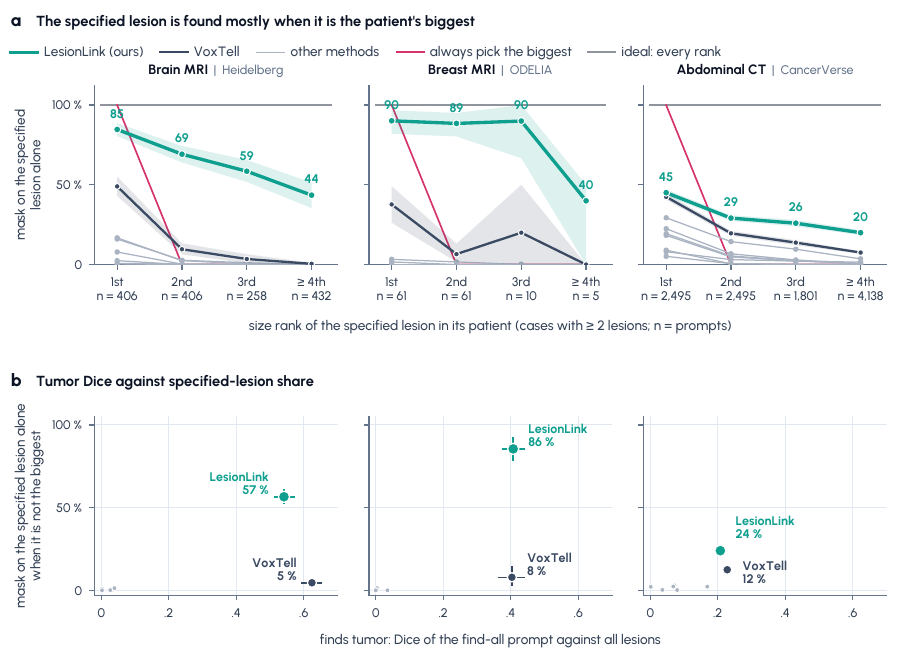}
  \caption{VoxTell finds the specified lesion mostly when it is the patient's biggest, the other text-promptable models
    rarely at all; the curves of \methodname{} fall more slowly.
    (a) Share of prompts whose mask lies on the specified lesion alone (\figureref{fig:teaser}c), by that lesion's size
    rank (by volume, 1 = biggest; patients with at least two lesions). Grey: the other methods, incl.\ RepConTUR.
    (b) Finding tumor (find-all Dice against all lesions) against segmenting the specified lesion when it is not
    the patient's biggest (share of these prompts).
    Bands and bars: 95\,\% bootstrap intervals over patients. Brain: both sequences pooled; breast: subtraction
    image.}
  \label{fig:results}
\end{figure}

\begin{figure}[t]
  \centering
  \includegraphics[width=\textwidth]{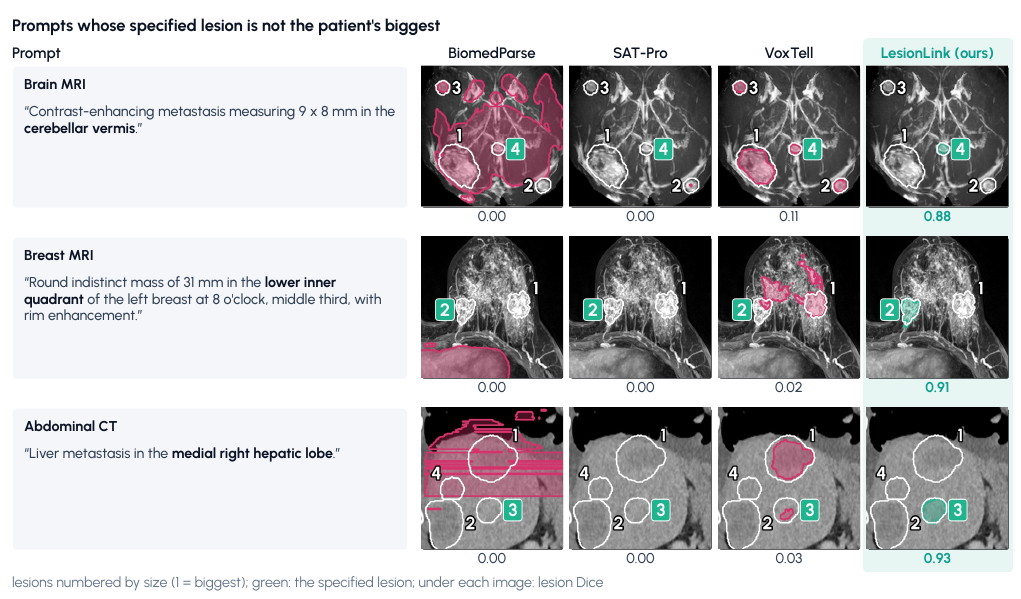}
  \caption{One prompt per dataset whose specified lesion (green) is not the patient's biggest. Masks on it
    are green, others magenta. Brain, breast: axial MIP; abdomen: coronal.}
  \label{fig:qualitative}
\end{figure}

\paragraph{Text-promptable models rarely segment the specified lesion.}
When the specified lesion is not the patient's biggest, the text-promptable models rarely segment it
(\figureref{fig:teaser}c): VoxTell segments it in 5, 8 and 12\,\% of these prompts on brain, breast and abdomen, the other six
models (two of them out of domain on MRI) in at most 3\,\%.
On brain and breast MRI, VoxTell has a bias towards the biggest lesion: its mask covers the biggest lesion alone in
26 and 22\,\% of these prompts and several lesions, usually including the biggest, in 37 and 45\,\%; it rarely lands
on another single lesion (7 and 0\,\%). On the abdomen, biggest and other lesions are hit about equally often (15
and 14\,\%).
The other six models mostly flood the image or return no lesion.
VoxTell's find-all mask, which never sees the sentence, lands on the biggest lesion alone about as often (29, 17
and 18\,\% of these prompts), so the sentence changes little.
Missed small lesions explain only part of this: when VoxTell's own find-all mask covers the specified lesion, its
prompted mask lies on that lesion in only 10\,\% (brain) and 12\,\% (breast) of cases
(\appendixref{app:visible}).
The rank curves show the bias directly: on the brain, VoxTell's share falls from 49\,\% at rank~1 to under 1\,\%
from rank~4 on (\figureref{fig:results}a).
Finding tumor is not finding the specified lesion: VoxTell has the highest find-all Dice on the brain
(\figureref{fig:results}b).

\paragraph{\methodname{} segments the specified lesion more often on every dataset.}
When the specified lesion is not the patient's biggest, \methodname{} segments it in 57\,\% [52, 61] of these
prompts on the brain, 86\,\% [78, 92] on the breast and 24\,\% [23, 25] on the abdomen, against 5, 8 and 12\,\% for
VoxTell (\figureref{fig:teaser}c).
Its rank curves fall far more slowly (\figureref{fig:results}a).
Over all prompts, \methodname{} has the highest Hit@0.1 and lesion Dice on every dataset (\figureref{fig:main},
\tableref{tab:main}), e.g., lesion Dice 0.51 and 0.76 on brain and breast against 0.23 and 0.39 for VoxTell.
The gain is smallest on the abdominal CT (lesion Dice 0.24 against 0.16; examples: \figureref{fig:qualitative}).
Given one sentence at a time, as the text-promptable models are, it still segments the specified lesion in 53,
82 and 23\,\% of these prompts (\appendixref{app:single}), and on the brain without stated size or rank
in 52\,\% (\appendixref{app:nosize}).

\paragraph{\methodname{} finds the specified lesion more often than a model trained on reports.}
On the abdominal CT, \methodname{} has a higher lesion Dice (0.24 against 0.18) and Hit@0.1 (32 against 29\,\%;
\tableref{tab:main}) than RepConTUR, which was trained on abdominal CT with reports, and segments a specified lesion
that is not the biggest three times as often (24 against 8\,\%).
The global Dice reverses this gap (0.40 against 0.36; \figureref{fig:main}), as RepConTUR tends to over-segment
(median mask 3.2 times the specified lesion, against 1.2).

\paragraph{An agent in a harness outperforms a fixed pipeline.}
A fixed pipeline already helps: on the brain (\appendixref{app:components}), matching the sentences, read by
hand-written rules, to the components of VoxTell's find-all mask raises the share from 5 to 39\,\%.
But it can only pick what VoxTell finds, and VoxTell misses many small metastases.
The agent works around this: planning from the registry, it replaced VoxTell by a blob search of its own that finds
77 instead of 37\,\% of the metastases below 10\,mm (\appendixref{app:candidates}).
The share rises to 51\,\%, and the masks on the biggest lesion fall from 14 to 1\,\%.
The new search also picks up look-alikes such as vessels, and the agent's Look rejects many of them: the masks on no
lesion fall from 38 to 33\,\%, and the share reaches 57\,\%.
Without the harness, the same Qwen3.8-27B as a free agent with only nnInteractive's tools falls below VoxTell on
all three datasets (\tableref{tab:main,tab:subsets}).
Inside the harness, its plans passed the test loop after 4, 4 and 7 rounds (brain, breast, abdomen).

\section{Discussion and Conclusion}\label{sec:discussion}

\paragraph{Global Dice hides the bias towards the biggest lesion.}
Scored per lesion, text-promptable models tend to miss a specified lesion that is not the patient's biggest.
The class-wise global Dice by which they are typically scored hardly shows this, as a mask on the biggest lesion
covers most of the tumor: it puts VoxTell close to \methodname{} on the brain and RepConTUR above it on the abdomen
(\figureref{fig:main}).
Benchmarks for report-grounded segmentation should therefore score each mask against its specified lesion, as ours
does.

\paragraph{Explicit assignment, planned per task.}
VoxTell and RepConTUR pick the lesion implicitly and rarely segment a specified lesion that is not the biggest.
\methodname{} picks the lesion explicitly and plans the rest for each task: on the brain, it chose its own candidate
search, which finds many small metastases that VoxTell misses.
A fixed pipeline cannot make this choice, and a free agent without a harness falls below VoxTell.
\methodname{}'s steps are the same for all tasks; only the plan differs, written by the model from a short task
description before any evaluation, so a new task needs no training data or rules.

\paragraph{Limitations.}
When the total lesion volume is wanted, VoxTell remains the better tool (\figureref{fig:results}b).
\methodname{}'s most common miss is a mask on no lesion (33\,\% on the brain), some perhaps on unannotated lesions;
on the abdominal CT, its share of 24\,\% leaves room to improve, and clinical use needs a reader study first.
Our prompts describe one lesion each, as dictated while looking at it; finished reports, which tend to be vaguer, and
follow-up scans with treated lesions are left to future work.
Finally, we test one open-weight model and ablate on the brain only.

\paragraph{Conclusion.}
Text-promptable models rarely segment a specified lesion that is not the patient's biggest, and global Dice hides this.
By picking the lesion explicitly, \methodname{} segments it in 57\,\% of the brain, 86\,\% of the breast and
24\,\% of the abdominal prompts, against 5, 8 and 12\,\% for VoxTell.

\FloatBarrier

\acks{This work was supported by HELMHOLTZ IMAGING, a platform of the Helmholtz Information \& Data Science Incubator.
Benjamin Hamm was funded by the Vector Stiftung.
Maximilian Rouven Rokuss was supported by the Google PhD Fellowship Program.
Yannick Kirchhoff was funded by the Deutsche Forschungsgemeinschaft (DFG, German Research Foundation) -- 402688427 and
supported by the Helmholtz Association under the joint research program ``HIDSS4Health -- Helmholtz Information and
Data Science School for Health''.}

\bibliography{refs}
\newpage
\appendix

\section{Datasets and ethics approval}\label{app:datasets}
\tableref{tab:datasets} summarises the three datasets.
Each lesion has one prompt, so the number of prompts equals the number of lesions.
On the brain, every prompt is run on both sequences and the results are pooled, so the 548 prompts specifying a
non-biggest lesion are scored 1,096 times (\figureref{fig:teaser}c).
\begin{table}[h]
\centering
\caption{The three benchmark datasets. Case: one patient with one image session. Volumes are those of the
lesion masks; IQR: interquartile range.}
\label{tab:datasets}
\setlength{\tabcolsep}{3pt}
\footnotesize
\begin{tabular}{lrrr}
\toprule
 & Brain MRI & Breast MRI & Abdominal CT \\
\midrule
Source & Heidelberg & ODELIA & CancerVerse \\
Images & CE-MPRAGE and CE-SPACE & DCE subtraction & CT \\
Cases & 303 & 283 & 3,803 \\
Lesions (prompts) & 851 & 359 & 12,237 \\
Lesions per case, mean (max) & 2.8 (10) & 1.3 (5) & 3.2 (10) \\
Cases with $\geq$2 lesions & 203 (67\,\%) & 61 (22\,\%) & 2,495 (66\,\%) \\
Prompts on a non-biggest lesion & 548 (64\,\%) & 76 (21\,\%) & 8,434 (69\,\%) \\
Lesion volume, ml, median (IQR) & 0.18 (0.05--0.87) & 2.1 (0.8--4.8) & 1.8 (0.4--11.5) \\
Words per prompt, median (range) & 13 (7--28) & 20 (12--37) & 18 (5--34) \\
\bottomrule
\end{tabular}
\end{table}

\paragraph{Brain MRI.}
The 303 patients come from two studies of radiotherapy of brain metastases, CYBER-SPACE (176 patients) and
SPACE-RT (125), and 2 patients from both; each case is one MRI session with
CE-MPRAGE (0.9\,mm isotropic) and CE-SPACE (0.75\,mm isotropic).
The masks are the radiotherapy gross tumor volumes, each matched to one lesion of the report.
The metastases are small (median 0.18\,ml) and lie mostly in the frontal lobe (31\,\%), cerebellum (19\,\%),
parietal (16\,\%), temporal (13\,\%) and occipital lobe (12\,\%).

\paragraph{Breast MRI.}
The 283 exams come from all six ODELIA sites (Cambridge 97, Athens 48, Valencia 49, Nijmegen 15, Aachen 29,
Utrecht 45) and each has at least one malignant lesion.
Of the 359 lesions, 345 are malignant and 14 benign (benign lesions in exams that also have a malignant lesion).

\paragraph{Abdominal CT.}
CancerVerse (v3.5.1) provides lesion annotations for 13 organs.
For each patient, we select the annotated scan with the most lesions and include it if it contains one to ten lesions.
In this cohort, 65\,\% of lesions are in the liver, 12\,\% in the kidney, 5\,\% in the pancreas,
4\,\% in the colon and 3\,\% in the adrenal gland. The remaining 11\,\% are distributed across eight other organs.

\paragraph{Ethics approval and consent to participate.}
This work used data from two cohorts treated at the Department of Radiation Oncology, Heidelberg University
Hospital.
CYBER-SPACE is a prospective randomized phase II trial \citep{elshafie2025cyberspace} approved by the ethics
committee of the Medical Faculty Heidelberg on 21 September 2017 (S-448/2017) and registered at ClinicalTrials.gov
(NCT03303365); all patients gave written informed consent.
SPACE-RT comprises patients who underwent MRI-based planning for CyberKnife radiosurgery between May 2016 and
February 2018 \citep{welzel2022stereotactic}.
The retrospective analysis of both cohorts for this work was approved by the same ethics committee (S-823/2019,
approved 4 December 2019; amendment including CYBER-SPACE data approved 8 December 2020).

\section{Prompt construction}\label{app:prompts}
Each lesion has one prompt that describes this lesion alone; this appendix gives the source of the prompts on each
dataset. The prompts were fixed before any method was run and are identical for all methods.
On the abdominal CT and breast MRI, a language model wrote from each report one sentence per lesion; it received only
the report text and the number of annotated lesions, without any image, mask or measurement, so each size and
rank in a prompt is taken from the report; a location comes from the report or, where the report did not tell the
lesion apart, from the image (below).
Each sentence was then matched by hand to the mask of the lesion it describes.

\paragraph{Brain MRI.}
The prompts are the sentences of the clinical report, which lists each metastasis separately, as it was written for
radiotherapy planning.
A large language model (Kimi-K3, run locally) translated them from German and changed nothing else; for example, the
report sentence ``Noduläre KM-affine Metastase rechts temporal an das Tentorium cerebelli angrenzend'' became the
prompt ``Nodular contrast-enhancing metastasis in the right temporal, adjacent to the tentorium cerebelli.''

\paragraph{Abdominal CT.}
CancerVerse comes with one radiology report per scan, for example: ``Two hypervascular liver lesions in segments V/VI and VII/VIII are
suspicious for multifocal hepatocellular carcinoma (HCC). The lesion in segment V/VI is size-progressive since 2013
and the lesion in segment VII/VIII is new since 2013 -- a biopsy is recommended.''
For the 3,803 scans with one to ten lesions (\appendixref{app:datasets}), a large language model (Kimi-K3, run
locally) wrote one sentence per lesion in the style of the report.
Each sentence included the findings reported for that lesion; where the report described several lesions together,
each of their sentences builds on that shared description.
Before any method was run, each prompt was checked against the image, the lesion masks and the report, so that it
specifies exactly one lesion of the patient.
Where the report alone did not identify a lesion uniquely, location details from the image were added, in line with
a finding dictated while reading the scan, so that each prompt refers to a single lesion.
The reports are the source of the descriptions, not what is tested: the benchmark measures whether a method
segments the lesion that a description refers to, not how it copes with the wording of finished reports.
All methods receive the same sentences, and a method that uses a stated location gains from it, which is the
ability the benchmark tests.
The added locations also do not explain VoxTell's bias, as its find-all mask, which sees no sentence, shows it too
(\sectionref{sec:results}), and the brain prompts, where both the bias and \methodname{}'s lead are largest, are
unedited translations.
For this report, the two liver lesions became two prompts:
``Hypervascular lesion suspicious for HCC in liver segment V/VI'' and ``New hypervascular lesion suspicious for HCC in liver segment VII/VIII''.

\paragraph{Breast MRI.}
The lesion masks were created with an active-learning approach similar to that of Divide and Conquer
\citep{rokuss2025divide}.
The written reports follow the structure of the ACR BI-RADS MRI lexicon \citep{acr2025birads}, the reporting standard used
internationally, including in Europe.
As on the abdominal CT, Kimi-K3 turned each report into one sentence per lesion, with the same handling of lesions
described together and the same check before any method was run.
For example, one exam contains two masses in the left breast. The first prompt reads
``Irregular spiculated mass of 29 mm in the upper outer quadrant of the left breast at 1 o'clock, middle third.'' The second reads
``Oval circumscribed mass of 18 mm in the upper inner quadrant of the left breast at 10 o'clock, anterior third.''

\section{Outcome thresholds and contour quality}\label{app:outcome}
\paragraph{Thresholds.} The outcome rule (\sectionref{sec:benchmark}) has two thresholds, the coverage that
makes a mask cover several lesions (50\,\%) and the share of voxels on lesions below which it floods (10\,\%).
With coverage 25 to 75\,\% and flood 5 to 20\,\%, any method's specified-lesion share changes by at most 7 percentage
points; the thresholds mainly move masks between the biggest lesion and several lesions.

\paragraph{Contour quality.} The outcome \emph{specified lesion} says where a mask lies, not how well it outlines the
lesion, so \tableref{tab:contour} adds the lesion Dice on the same prompts.
When \methodname{}'s mask lies on the specified lesion, its median lesion Dice is 0.79 to 0.83.
Counting only masks that also reach a lesion Dice above 0.5 lowers its specified-lesion share by 3 to 4 percentage
points, to 53, 82 and 21\,\%, against 3, 4 and 8\,\% for VoxTell and 5\,\% for RepConTUR on the abdominal CT.

\begin{table}[h]
\centering
\caption{Contour quality on the prompts whose specified lesion is not the patient's biggest. \emph{Specified}: share of these prompts whose mask lies on the specified lesion alone (\%; \sectionref{sec:benchmark}). \emph{Specified, Dice $>$ 0.5}: the share whose mask also has a lesion Dice above 0.5 (\%). \emph{Lesion Dice}: over all of these prompts, misses included. \emph{Dice of specified}: median lesion Dice of the masks on the specified lesion ($n$: their number). 95\,\% bootstrap CIs over patients. Brain: both sequences pooled. RepConTUR: given the full report, abdominal CT only.}
\label{tab:contour}
\footnotesize
\begin{tabular}{llcccc}
\toprule
 & Method & Specified & \shortstack{Specified,\\Dice $>$ 0.5} & \shortstack{Lesion\\Dice} & \shortstack{Dice of specified,\\median ($n$)} \\
\midrule
Brain MRI & VoxTell & 5\,{\scriptsize[3,\,6]} & 3\,{\scriptsize[2,\,4]} & .09\,{\scriptsize[.08,\,.11]} & .63 (50) \\
 & \methodname{} & 57\,{\scriptsize[52,\,61]} & 53\,{\scriptsize[49,\,58]} & .43\,{\scriptsize[.39,\,.47]} & .79 (620) \\
\midrule
Breast MRI & VoxTell & 8\,{\scriptsize[3,\,15]} & 4\,{\scriptsize[0,\,9]} & .15\,{\scriptsize[.11,\,.19]} & .45 (6) \\
 & \methodname{} & 86\,{\scriptsize[78,\,92]} & 82\,{\scriptsize[74,\,89]} & .67\,{\scriptsize[.61,\,.73]} & .82 (65) \\
\midrule
Abdominal CT & VoxTell & 12\,{\scriptsize[12,\,13]} & 8\,{\scriptsize[7,\,8]} & .11\,{\scriptsize[.11,\,.12]} & .61 (1,049) \\
 & RepConTUR & 8\,{\scriptsize[7,\,9]} & 5\,{\scriptsize[5,\,6]} & .12\,{\scriptsize[.12,\,.13]} & .67 (681) \\
 & \methodname{} & 24\,{\scriptsize[23,\,25]} & 21\,{\scriptsize[20,\,23]} & .19\,{\scriptsize[.18,\,.20]} & .83 (2,021) \\
\bottomrule
\end{tabular}
\end{table}

\section{Dice and Hit@0.1 with confidence intervals}\label{app:all}
\figureref{fig:main} shows Hit@0.1 and global Dice; \tableref{tab:main} adds the lesion Dice and the 95\,\% confidence
intervals of every method on the three datasets.
Only the nnInteractive agent (Qwen) ran on part of the data, and its cells carry an asterisk.
\begin{table}[h]
\centering
\caption{All results, one sentence per lesion (\figureref{fig:main} shows Hit@0.1 and global Dice). \emph{Global Dice} (the usual class-wise score): per patient, all of a method's masks against all lesions. \emph{Lesion Dice}: each sentence's mask against the lesion it specifies. \emph{Hit@0.1}: share of sentences whose mask overlaps the specified lesion with IoU\,$>$\,0.1 (\%). Brackets: 95\,\% bootstrap CIs over patients; bold: best, underlined: second best per column (oracle not ranked). Brain: both sequences pooled. nnInteractive agent (Qwen): the same Qwen3.8-27B as a free agent with only nnInteractive's tools, without our workflow, registry or guardrails. Oracle click: nnInteractive given one click at the centre of the specified lesion's ground-truth mask, an upper bound for the drawing step; *: on a subset of the data (\appendixref{app:cv-subset}); RepConTUR~\citep{lee2026repcontur}: a model for abdominal CT trained with reports, given the sentence and the scan's full report; --: not applicable (CT only).}
\label{tab:main}
\setlength{\tabcolsep}{0.7pt}
\renewcommand{\arraystretch}{1.1}
\footnotesize
\begin{tabular}{lccccccccc}
\toprule
 & \multicolumn{3}{c}{\normalsize Brain MRI} & \multicolumn{3}{c}{\normalsize Breast MRI} & \multicolumn{3}{c}{\normalsize Abdominal CT} \\
\cmidrule(lr){2-4}\cmidrule(lr){5-7}\cmidrule(lr){8-10}
Method & \shortstack{Global\\Dice} & \shortstack{Lesion\\Dice} & Hit@0.1 & \shortstack{Global\\Dice} & \shortstack{Lesion\\Dice} & Hit@0.1 & \shortstack{Global\\Dice} & \shortstack{Lesion\\Dice} & Hit@0.1 \\
\midrule
\multicolumn{10}{l}{\textbf{Text-promptable models}} \\
BiomedParse & .05 & .02\,{\scriptsize[.01,\,.02]} & 2\,{\scriptsize[1,\,2]} & .00 & .00\,{\scriptsize[.00,\,.00]} & 0\,{\scriptsize[0,\,0]} & .06 & .02\,{\scriptsize[.02,\,.02]} & 4\,{\scriptsize[3,\,4]} \\
BiomedParse v2 & .08 & .02\,{\scriptsize[.02,\,.03]} & 4\,{\scriptsize[3,\,5]} & .00 & .00\,{\scriptsize[.00,\,.00]} & 0\,{\scriptsize[0,\,0]} & .17 & .07\,{\scriptsize[.07,\,.08]} & 13\,{\scriptsize[12,\,13]} \\
SAT-Pro & .02 & .00\,{\scriptsize[.00,\,.01]} & 1\,{\scriptsize[0,\,1]} & .05 & .04\,{\scriptsize[.03,\,.05]} & 6\,{\scriptsize[4,\,9]} & .01 & .01\,{\scriptsize[.01,\,.01]} & 1\,{\scriptsize[1,\,2]} \\
UniBiomed & .01 & .00\,{\scriptsize[.00,\,.01]} & 0\,{\scriptsize[0,\,1]} & .00 & .00\,{\scriptsize[.00,\,.00]} & 0\,{\scriptsize[0,\,0]} & .05 & .02\,{\scriptsize[.02,\,.02]} & 3\,{\scriptsize[3,\,3]} \\
M3D-LaMed & .01 & .00\,{\scriptsize[.00,\,.01]} & 1\,{\scriptsize[0,\,1]} & .00 & .00\,{\scriptsize[.00,\,.00]} & 0\,{\scriptsize[0,\,0]} & .10 & .04\,{\scriptsize[.04,\,.04]} & 8\,{\scriptsize[8,\,9]} \\
SegVol & .00 & .00\,{\scriptsize[.00,\,.00]} & 0\,{\scriptsize[0,\,0]} & .00 & .00\,{\scriptsize[.00,\,.00]} & 0\,{\scriptsize[0,\,0]} & .11 & .03\,{\scriptsize[.03,\,.03]} & 6\,{\scriptsize[5,\,6]} \\
VoxTell & \underline{.63} & \underline{.23}\,{\scriptsize[.21,\,.25]} & \underline{36}\,{\scriptsize[33,\,39]} & \underline{.46} & \underline{.39}\,{\scriptsize[.35,\,.43]} & \underline{58}\,{\scriptsize[52,\,63]} & .31 & .16\,{\scriptsize[.16,\,.17]} & 26\,{\scriptsize[25,\,27]} \\
\midrule
\multicolumn{10}{l}{\textbf{Lesion grounding}} \\
\begin{tabular}[c]{@{}l@{}}nnInteractive\\agent (Qwen)\end{tabular} & .37\textsuperscript{*} & .18\textsuperscript{*}\,{\scriptsize[.15,\,.20]} & 22\textsuperscript{*}\,{\scriptsize[18,\,25]} & .25 & .22\,{\scriptsize[.18,\,.26]} & 30\,{\scriptsize[25,\,35]} & .15\textsuperscript{*} & .09\textsuperscript{*}\,{\scriptsize[.07,\,.11]} & 13\textsuperscript{*}\,{\scriptsize[11,\,16]} \\
\begin{tabular}[c]{@{}l@{}}RepConTUR\end{tabular} & -- & -- & -- & -- & -- & -- & \textbf{.40} & \underline{.18}\,{\scriptsize[.18,\,.19]} & \underline{29}\,{\scriptsize[28,\,30]} \\
\methodname{} (ours) & \textbf{.70} & \textbf{.51}\,{\scriptsize[.47,\,.54]} & \textbf{65}\,{\scriptsize[61,\,69]} & \textbf{.78} & \textbf{.76}\,{\scriptsize[.73,\,.78]} & \textbf{94}\,{\scriptsize[91,\,96]} & \underline{.36} & \textbf{.24}\,{\scriptsize[.23,\,.24]} & \textbf{32}\,{\scriptsize[31,\,33]} \\
\midrule
\textit{\begin{tabular}[c]{@{}l@{}}Oracle click\\(upper bound)\end{tabular}} & .71 & .69\,{\scriptsize[.67,\,.71]} & 91\,{\scriptsize[90,\,93]} & .81 & .80\,{\scriptsize[.78,\,.81]} & 100\,{\scriptsize[99,\,100]} & .59 & .64\,{\scriptsize[.63,\,.65]} & 85\,{\scriptsize[85,\,86]} \\
\bottomrule
\end{tabular}
\end{table}

\paragraph{Data subsets.}\label{app:cv-subset}
The agent takes about an hour per scan (median 72 minutes), so we could not run it on all scans.
On the breast it ran on all 283 exams.
On the brain it ran on all 303 patients but on CE-SPACE only, so its brain cells are computed on the CE-SPACE images.
On the abdomen it ran on 300 of the 3,803 CancerVerse scans: we put the scans in a random order with a fixed seed,
using only their identifiers and not the images, labels or reports, and took the first 300.
\tableref{tab:cv-subset} shows that this subset matches the full set in lesion count, size and location.
The agent's CIs come from a bootstrap over the patients or scans it ran on.

\paragraph{Comparison on the subsets.}
The agent's brain and abdomen cells thus cover less data than those of the other methods, so \tableref{tab:subsets}
gives VoxTell and \methodname{} on exactly the data the agent ran on.
There, as on the full breast dataset, the agent stays below both.

\begin{table}[h]
\centering
\caption{The CancerVerse subset of the nnInteractive agent against all CancerVerse scans of the benchmark.}
\label{tab:cv-subset}
\footnotesize
\begin{tabular}{lrr}
\toprule
 & Subset & All scans \\
\midrule
Scans & 300 & 3,803 \\
Prompts (lesions) & 903 & 12,237 \\
Lesions per scan, mean & 3.0 & 3.2 \\
Scans with $\geq$2 lesions & 65\,\% & 66\,\% \\
Prompts specifying a lesion that is not the scan's biggest & 67\,\% & 69\,\% \\
Lesions in the liver & 64\,\% & 65\,\% \\
Median lesion volume (ml) & 2.1 & 1.8 \\
\bottomrule
\end{tabular}
\end{table}

\begin{table}[h]
\centering
\caption{The nnInteractive agent (Qwen) against VoxTell and \methodname{} on its data subsets. Metrics as in \tableref{tab:main}.}
\label{tab:subsets}
\footnotesize
\begin{tabular}{lcccccc}
\toprule
 & \multicolumn{3}{c}{Brain MRI, CE-SPACE} & \multicolumn{3}{c}{Abdominal CT, 300 scans} \\
\cmidrule(lr){2-4}\cmidrule(lr){5-7}
Method & \shortstack{Global\\Dice} & \shortstack{Lesion\\Dice} & Hit@0.1 & \shortstack{Global\\Dice} & \shortstack{Lesion\\Dice} & Hit@0.1 \\
\midrule
VoxTell & 0.67 & 0.24 & 39\,\% & 0.28 & 0.15 & 24\,\% \\
\begin{tabular}[c]{@{}l@{}}nnInteractive\\agent (Qwen)\end{tabular} & 0.37 & 0.18 & 22\,\% & 0.15 & 0.09 & 13\,\% \\
\methodname{} (ours) & 0.74 & 0.55 & 72\,\% & 0.35 & 0.24 & 32\,\% \\
\bottomrule
\end{tabular}
\end{table}

\section{Biggest-lesion bias and missed small lesions}\label{app:visible}
VoxTell misses many small brain metastases (\appendixref{app:candidates}), and a specified lesion that is not the
patient's biggest is often small, so its low share on the specified lesion could come from missed lesions alone.
To separate the two, we split the prompts whose specified lesion is not the patient's biggest by whether VoxTell's own
find-all mask covers the specified lesion to at least half its volume (brain 360 of 1,096 prompts, breast 50 of 76).
VoxTell can find these lesions, but its prompted mask lies on the specified lesion in only
10\,\% on the brain and 12\,\% on the breast, and covers the biggest lesion, alone or with others, in 71 and 70\,\%.
On the 594 brain prompts whose lesion the find-all mask does not touch, the mask lies on the specified lesion in
under 1\,\% and on no lesion, or floods the image, in 40\,\%.
Missed small lesions thus explain part of the low share, but on lesions VoxTell can find, its masks still tend
towards the biggest.

\section{\methodname{} given one sentence at a time}\label{app:single}
The submitted \methodname{} reads all sentences of a report and assigns one lesion to each jointly
(\sectionref{sec:agent}), while the text-promptable models receive one sentence at a time.
To compare on the same input, we rerun \methodname{} on each sentence as if it were the only one of its case, from
the stored run: the candidates are the case-wide ones plus this sentence's own search, Qwen judges the case-wide
candidates and this sentence's own shortlist (answers for candidates it had not judged before were requested anew,
with the same settings), and the sentence takes its best-fitting candidate instead of the joint assignment.
Sentences whose pick did not change keep their mask; the others are drawn again by the same Draw step.
\tableref{tab:single} gives the result.
Without the joint assignment, two sentences of one case sometimes pick the same lesion; the specified-lesion share falls
by 4 percentage points on brain and breast MRI and by 1 on the abdominal CT, and stays far above VoxTell's.

\begin{table}[h]
\centering
\caption{\methodname{} given one sentence at a time, as the text-promptable models are, against the submitted run that assigns all sentences of a report jointly. \emph{Lesion Dice} and \emph{Hit@0.1} as in \tableref{tab:main}. \emph{Specified}: share of the prompts whose specified lesion is not the patient's biggest whose mask lies on that lesion alone (\%; \sectionref{sec:benchmark}), with 95\,\% bootstrap CIs over patients. \emph{One sentence}: each sentence as the only one of its case; \emph{joint}: the submitted run.}
\label{tab:single}
\setlength{\tabcolsep}{2.5pt}
\footnotesize
\begin{tabular}{lccccccccc}
\toprule
 & \multicolumn{3}{c}{Brain MRI} & \multicolumn{3}{c}{Breast MRI} & \multicolumn{3}{c}{Abdominal CT} \\
\cmidrule(lr){2-4}\cmidrule(lr){5-7}\cmidrule(lr){8-10}
Method & \shortstack{Lesion\\Dice} & Hit@0.1 & Specified & \shortstack{Lesion\\Dice} & Hit@0.1 & Specified & \shortstack{Lesion\\Dice} & Hit@0.1 & Specified \\
\midrule
VoxTell & .23 & 36 & 5\,{\scriptsize[3,\,6]} & .39 & 58 & 8\,{\scriptsize[3,\,15]} & .16 & 26 & 12\,{\scriptsize[12,\,13]} \\
\methodname{}, one sentence & .49 & 62 & 53\,{\scriptsize[49,\,57]} & .74 & 91 & 82\,{\scriptsize[74,\,89]} & .25 & 33 & 23\,{\scriptsize[22,\,24]} \\
\methodname{}, joint & .51 & 65 & 57\,{\scriptsize[52,\,61]} & .76 & 94 & 86\,{\scriptsize[78,\,92]} & .24 & 32 & 24\,{\scriptsize[23,\,25]} \\
\bottomrule
\end{tabular}
\end{table}

\section{\methodname{} with neither size nor rank}\label{app:nosize}
Some reports state the size of a lesion or its rank among the patient's lesions (``the smaller of two''), and when
a report does, the size or rank is also in the prompt.
\methodname{} uses it twice: the local search looks for a lesion of that size, and the assignment favours candidates
whose measured size is close to it (\sectionref{sec:agent}).
To see how much of its lead rests on them, we removed size and rank from the brain prompts and kept everything else,
including words such as ``small'' or ``punctate''.
\methodname{} then ran with the submitted settings.
With neither size nor rank, lesion Dice, Hit@0.1 and the specified-lesion share decrease slightly (\tableref{tab:nosize}):
\methodname{} segments the specified lesion for 52 instead of 57\,\% of the prompts whose specified lesion is not the
biggest, compared with 5\,\% for VoxTell.
Size and rank therefore improve the assignment, but \methodname{}'s advantage does not depend on them.

\begin{table}[h]
\centering
\caption{\methodname{} on the brain prompts with neither size nor rank, against the submitted run and VoxTell; both sequences pooled. \emph{Lesion Dice} and \emph{Hit@0.1} as in \tableref{tab:main}. On the prompts whose specified lesion is not the patient's biggest: share of masks on that lesion alone (\emph{Specified}, with 95\,\% bootstrap CIs over patients), on the biggest lesion alone (\emph{Biggest}) and empty (\emph{None}), in \%.}
\label{tab:nosize}
\footnotesize
\begin{tabular}{lccccc}
\toprule
Method & \shortstack{Lesion\\Dice} & Hit@0.1 & Specified & Biggest & None \\
\midrule
VoxTell & .23 & 36 & 5\,{\scriptsize[3,\,6]} & 26 & 25 \\
\methodname{}, neither size nor rank & .45 & 59 & 52\,{\scriptsize[47,\,56]} & 3 & 34 \\
\methodname{}, with size and rank & .51 & 65 & 57\,{\scriptsize[52,\,61]} & 2 & 33 \\
\bottomrule
\end{tabular}
\end{table}

\section{Ablation of \methodname{}'s parts}\label{app:components}
\methodname{} has four parts that a text-promptable model lacks: candidates from Qwen's planned search, Qwen's Read of
the sentence, Qwen's Look at each candidate, and the assignment of one candidate to each sentence.
To measure what each part adds, we replace parts by stand-ins on the brain and keep everything else from the
submitted run: its candidates, Qwen's stored answers, the scores and the Draw step; no new answer is asked from Qwen.
Read becomes regular expressions written for this task without looking at any prompt or ground truth: the side, a
size in mm or cm, the region names the FastSurfer localiser knows and comparatives such as ``the larger of two''; the
per-sentence search reruns with them.
Without Look, every candidate gets the same lesion evidence, so Qwen's answers drop out of the score.
The first variant also replaces the planned search by VoxTell: its candidates are the connected components of
VoxTell's find-all mask, and its mask is the assigned component.

Most of the gain over VoxTell comes from the assignment (\tableref{tab:components}).
On VoxTell's own find-all components, matching each sentence to one lesion raises the share of prompts whose specified
lesion, not the patient's biggest, is segmented from 5 to 39\,\%, and roughly halves the masks on the biggest
lesion (14 instead of 26\,\%).
VoxTell's find-all mask thus often holds the specified lesion, but its prompted mask tends to return the biggest one.
Qwen's planned blob search raises the share to 51\,\% and leaves only 1\,\% of masks on the biggest lesion, as it
finds many small metastases that VoxTell misses (\appendixref{app:candidates}); in exchange, more masks lie
on no lesion (38 instead of 27\,\%).
Qwen's Look raises it to 57\,\% and lowers the masks on no lesion from 38 to 33\,\%, as it steers the pick away from
candidates that are no lesion, such as vessels.
Qwen's Read is as good as the regular expressions (57\,\% either way), although these have a large advantage:
they were written by hand for this one task, its wording and its localiser's region names, and the curated brain
prompts use fixed terms without typos, which a literal pattern needs.
Qwen reaches the same from a short task description alone, and the same model reads the sentences of all three
tasks, where rules would have to be written anew for each task, wording and localiser.

\begin{table}[h]
\centering
\caption{Ablation of \methodname{}'s parts on the brain; both sequences pooled. From the submitted run, parts are replaced by stand-ins; the assignment of one candidate to each sentence is the same in every row, and the last row is \methodname{}. \emph{Candidates}: Qwen's planned search, or the connected components of VoxTell's find-all mask. \emph{Read}: Qwen, or regular expressions written for this task without looking at the prompts. \emph{Look}: Qwen's stored answers, or none (--). \emph{Lesion Dice} and \emph{Hit@0.1} as in \tableref{tab:main}. On the prompts whose specified lesion is not the patient's biggest: share of masks on that lesion alone (\emph{Specified}, with 95\,\% bootstrap CIs over patients), on the biggest lesion alone (\emph{Biggest}) and on no lesion (\emph{None}), in \%.}
\label{tab:components}
\setlength{\tabcolsep}{3pt}
\footnotesize
\begin{tabular}{lllccccc}
\toprule
Candidates & Read & Look & \shortstack{Lesion\\Dice} & Hit@0.1 & Specified & Biggest & None \\
\midrule
\multicolumn{3}{l}{VoxTell, one sentence} & .23 & 36 & 5\,{\scriptsize[3,\,6]} & 26 & 25 \\
\midrule
VoxTell find-all & rules & -- & .39 & 51 & 39\,{\scriptsize[35,\,43]} & 14 & 27 \\
Qwen's plan & rules & -- & .46 & 59 & 51\,{\scriptsize[47,\,56]} & 1 & 38 \\
Qwen's plan & Qwen & -- & .46 & 59 & 52\,{\scriptsize[48,\,57]} & 1 & 38 \\
Qwen's plan & rules & Qwen & .51 & 65 & 57\,{\scriptsize[52,\,61]} & 2 & 33 \\
\midrule
Qwen's plan & Qwen & Qwen & .51 & 65 & 57\,{\scriptsize[52,\,61]} & 2 & 33 \\
\bottomrule
\end{tabular}
\end{table}

\section{Candidate recall on the brain}\label{app:candidates}
The registry offers VoxTell to find candidates, but Qwen's brain plan uses a search of its own instead,
a multiscale LoG blob search (\sectionref{sec:agent}).
A lesion that is not among the candidates cannot be assigned to its sentence, so we compare how many lesions each
of the two finds.
For each ground-truth lesion of the 303 patients, on both sequences (851 lesions, 1,701 masks; one lesion has no
CE-SPACE mask), we check whether it is among the case-wide candidates, i.e. whether the peak or centre of a candidate blob lies on
it, and whether VoxTell's find-all mask overlaps it by at least one voxel.
The VoxTell criterion is the more lenient one and the per-sentence search is not counted, so the comparison
favours VoxTell.
Both find about nine in ten lesions of 10\,mm or more (91\,\%), but below 10\,mm
the blob search finds 77\,\% and VoxTell 37\,\%, and below 5\,mm 60 against 6\,\% (\tableref{tab:candidates}).
The gap is largest on CE-MPRAGE, where VoxTell finds 24\,\% of the lesions below 10\,mm and the blob search 74\,\%.
Of all 1,701 masks, 426 are found by the blob search alone and 52 by VoxTell alone.

\begin{table}[h]
\centering
\caption{Brain lesions among the candidates, by maximum diameter: the blob search of Qwen's brain plan against VoxTell's find-all mask, in \% of the lesion masks (851 lesions, 1,701 masks: both sequences pooled; per sequence: CE-MPRAGE / CE-SPACE).}
\label{tab:candidates}
\footnotesize
\begin{tabular}{lrcccc}
\toprule
Diameter (mm) & Masks & Blob search & VoxTell & Blob search (M / S) & VoxTell (M / S) \\
\midrule
$<$\,5 & 268 & 60 & 6 & 57 / 63 & 0 / 13 \\
5--10 & 660 & 84 & 50 & 81 / 88 & 34 / 66 \\
10--20 & 519 & 88 & 87 & 84 / 92 & 83 / 92 \\
$\geq$\,20 & 254 & 98 & 98 & 98 / 98 & 97 / 98 \\
\midrule
All & 1,701 & 84 & 62 & 81 / 86 & 53 / 70 \\
\bottomrule
\end{tabular}
\end{table}

\end{document}